\documentclass[11pt,letterpaper]{article}
\usepackage[T1]{fontenc}
\usepackage[utf8]{inputenc}
\usepackage{lmodern}
\usepackage[margin=0.95in]{geometry}
\usepackage{amsmath,amssymb}
\usepackage{graphicx,booktabs,tabularx}
\newcommand{\href}[2]{\leavevmode\pdfstartlink attr{/Border[0 0 0]} user{/Subtype/Link/A<</S/URI/URI(\pdfescapestring{\detokenize{#1}})>>}#2\pdfendlink}
\title{\bfseries PhysOne 1.0: Geometry-Aware Attention and\\ Mixture-of-Experts for Physics\\ Foundation Model}
\author{%
  Jiashan Gao\textsuperscript{1},\ Kaifeng Jiang\textsuperscript{1},\ Ruijie Wang\textsuperscript{1},\ Haixu Zhao\textsuperscript{1},\ and Hao Chen\textsuperscript{1}\\[0.6em]
  \normalsize\textsuperscript{1}R\&D Department, Shanghai Suochen Information Technology Co., Ltd., Shanghai 200021, China%
}
\date{}
\makeatletter
\newenvironment{inlinefigure}
  {\par\addvspace{.75\baselineskip}\noindent\begin{minipage}{\linewidth}\centering\def\@captype{figure}}
  {\end{minipage}\par\addvspace{.7\baselineskip}}
\makeatother
\newcommand{\fieldcolumns}{%
  \noindent\hbox to \linewidth{\hskip.047\linewidth
    \hbox to .29\linewidth{\hfil Ground truth\hfil}%
    \hbox to .29\linewidth{\hfil Prediction\hfil}%
    \hbox to .29\linewidth{\hfil Absolute error\hfil}\hfil}\par\vspace{2pt}}
\begin{document}
\maketitle

\begin{abstract}
Training a single neural simulator across engineering domains is difficult because both the geometry and the governing equations vary across tasks. We introduce PhysOne, a sparse neural operator that shares geometric representations across domains and uses specialized experts for physics-dependent transformations. A continuous encoder represents each computational point using its coordinates and the available geometric, material, boundary, and operating-condition data. Multiscale attention captures interactions between points using relative position, orientation, and neighborhood structure. A top-$k$ router combines local features with a global summary of the geometry to select experts at each point. A shared expert and cross-physics memory connect the tasks, while task-specific decoders recover fields with different physical meanings and dimensions. We evaluated the model in aircraft aerodynamics, vehicle crash dynamics, metamaterial acoustics, and automotive electromagnetics. The best relative $L_2$ errors of PhysOne were 0.0645 for AirCraft, 0.0042 for Car-Crash, 0.0160 for Helmholtz, 0.0157 for the electromagnetic near field, and 0.0047 for the far field.

\smallskip
\noindent\textbf{Project page.} \href{https://github.com/hangzhou-suochen/PhysOne-1.0}{https://github.com/hangzhou-suochen/PhysOne-1.0}
\end{abstract}


\section{Introduction}\label{sec:1}

High-fidelity simulation underpins engineering design, yet repeatedly solving partial differential equations (PDEs) over large and complex geometries remains expensive. This cost motivates neural operators, which approximate mappings from problem configurations to physical fields and amortize computation across repeated queries. Fourier Neural Operators (FNO)~\cite{ref1} established a general operator-learning paradigm, while MeshGraphNets~\cite{ref2} showed that learned simulators can operate directly on computational meshes. Such models have significantly expanded the range of physical systems accessible to learning-based simulation. The harder question is whether their capabilities can be consolidated into one transferable simulator across genuinely different engineering physics.

This setting exhibits two coupled forms of heterogeneity. The first is geometric: computational domains may be represented by irregular surfaces, volumetric meshes, point samples, or frequency-dependent observation grids, with widely varying resolutions and boundary descriptions. The second is operator-level: aerodynamic flow, nonlinear impact mechanics, acoustic wave propagation, and electromagnetics differ in their dynamics, material interactions, numerical conditioning, and output variables. A unified model must therefore accommodate both changing geometry and changing governing laws. Mapping all domains to a common tensor representation can obscure geometry-specific information; conversely, sharing a single dense solution operator across incompatible tasks may introduce competition for model capacity. Increasing model size alone does not resolve this tension.

Progress on geometry-aware operator learning addresses the first challenge. GNOT~\cite{ref3} handles irregular inputs with attention-based operator learning, GINO~\cite{ref4} connects irregular geometries to latent operator computation, and GAOT~\cite{ref5} incorporates geometric information and multiscale attention for arbitrary-domain PDEs. Together, these studies show that spatial structure must be represented explicitly rather than treated as incidental input metadata. However, geometric flexibility does not by itself specify which operator parameters should be shared when the equations and physical response mechanisms change substantially across tasks.

Progress on physics foundation models and sparse specialization addresses complementary aspects of the second challenge. MORPH~\cite{ref6} considers heterogeneous data modalities in PDE pre-training, while GeoPT~\cite{ref7} leverages geometry-based pre-training to support transfer to industrial simulations. Other pretrained operator frameworks, including Walrus~\cite{ref12}, DPOT~\cite{ref13}, and Poseidon~\cite{ref14}, further illustrate the growing interest in reusable physical representations. Separately, MoE-POT~\cite{ref8}, NESTOR~\cite{ref9}, and SPEAR~\cite{ref15} investigate expert specialization and selective computation for heterogeneous PDEs. These lines of work establish important precedents for both geometric reuse and expert allocation. The narrower question pursued here is how to make the allocation of operator capacity depend explicitly on local and global geometry, rather than treating domain identity as the sole basis for specialization, while retaining distinct output representations and sparse active computation.

Our starting hypothesis is that geometric interaction structure is more shareable across domains than the complete solution operator. Relative displacement, neighborhood connectivity, surface orientation, and boundary proximity are recurring descriptors across engineering meshes, although the physical effects associated with these descriptors are not necessarily the same. We therefore distinguish a shared representation layer, which computes geometry-conditioned interactions, from a specialized operator layer, which models physics-dependent responses. This distinction does not presume that acoustic, fluid, structural, and electromagnetic systems obey a common governing equation; it asks whether reusable geometric features can be learned without suppressing equation-specific computation.

To study this hypothesis, we propose PhysOne, a geometry-conditioned sparse neural operator. First, a continuous encoder integrates coordinates, geometric descriptors, available material and boundary channels, and operating conditions without requiring all tasks to share a regular grid. Second, a multiscale geometric attention operator uses an explicit relative-geometric bias to mix information across local neighborhoods and reference locations. Geometric bias in attention provides the common representation on which spatially adaptive expert routing operates. Third, a top-$k$ MoE layer combines a shared expert with routed experts, where routing depends on each location's representation, a permutation-invariant summary of the full geometry, and operating conditions. A learnable cross-physics memory and task-specific decoders complete the architecture, allowing different outputs---such as aerodynamic fields, per-node displacement responses, complex acoustic pressure, and electromagnetic quantities---to retain their native semantics. The experiments compare this architecture with independently trained operators and dense shared models on the same data splits.

We ground the formulation in four deliberately contrasting engineering tasks: full-aircraft aerodynamic field prediction, automotive crash response, Helmholtz propagation in crystalline acoustic metamaterials, and near-/far-field electromagnetics around an automotive roof aperture. The four tasks differ not only in their physical equations but also in the kind of generalization their held-out splits probe.

The contributions of this work are organized around three points:

\begin{enumerate}

\item A geometry--operator decomposition for heterogeneous physics. We formulate a unified geometry-and-condition-to-field setting in which irregular two- and three-dimensional input geometries share a continuous representation while different target fields retain task-specific decoders.

\item A spatially geometry-conditioned sparse operator architecture. PhysOne couples multiscale relative-geometric attention with local-and-global-context MoE routing, combining shared and specialized operator capacity without requiring dense activation of every expert. Cross-physics memory provides an additional, explicitly testable mechanism for latent reuse.

\item A four-domain evaluation. We trained and compared independent single-domain operators, a dense shared model, a geometry-aware shared model, and the complete PhysOne architecture. We report the task-level errors of PhysOne and examine how the predicted fields vary with geometry and operating conditions.

\end{enumerate}

\section{Related Work}\label{sec:2}

\subsection{Geometry-aware neural operators}\label{sec:2.1}

Neural operators learn mappings between functions and have progressively extended from structured discretizations to irregular engineering geometries. The Fourier Neural Operator (FNO)~\cite{ref1} established a spectral formulation for parametric PDEs, whereas mesh-based simulators such as MeshGraphNets~\cite{ref2} demonstrated learning directly from computational connectivity. Subsequent operator architectures addressed geometric variability more explicitly. GNOT~\cite{ref3} combines heterogeneous attention with geometric gating for irregular inputs and multiscale problems. GINO~\cite{ref4} maps irregular spatial samples to and from a latent regular grid using graph operators, while incorporating geometric information to handle varying three-dimensional domains. Transolver~\cite{ref16} aggregates mesh points into learned physical states to reduce the cost of attention. Transolver++~\cite{ref21} extends this approach to million-point geometries. GINOT~\cite{ref11} encodes variable-density surface point clouds and incorporates geometry into query-dependent decoding; GAOT~\cite{ref5} couples multiscale attentional graph operators with geometry embeddings and transformer processing for arbitrary-domain PDEs.

A related line of work studies how spatial relations should enter operator attention. PiT~\cite{ref18} constructs attention weights from the relative positions of sample points. GAOT~\cite{ref5} and Poseidon~\cite{ref14} also incorporate spatial information into attention. PDEformer~\cite{ref17} encodes the equation as a computational graph and evaluates its solution at query coordinates. These methods establish that geometry-conditioned attention, continuous spatial representations, and multiscale interaction are not, individually, new design principles. They primarily characterize approximation and computational behavior under geometric variation; they do not, by themselves, determine how a single model should allocate shared versus specialized capacity when both geometry and governing physics change.

\subsection{Foundation models for heterogeneous physical systems}\label{sec:2.2}

PDE foundation models seek reusable representations through pre-training across equations, conditions, or data modalities. DPOT~\cite{ref13} explores large-scale autoregressive operator pre-training, and Poseidon~\cite{ref14} combines multiscale operator learning with a pre-training strategy that exploits temporal structure. More recent systems explicitly broaden the data distribution. MORPH~\cite{ref6} supports heterogeneous spatial dimensionalities, resolutions, and scalar/vector fields through component-wise processing and inter-field attention. Walrus~\cite{ref12} learns from a diverse collection of primarily fluid-like continuum dynamics and addresses forecast stability and training across resolutions and dimensions. GeoPT~\cite{ref7} instead targets the high cost of labeled engineering simulations by augmenting abundant geometry with synthetic dynamics before adaptation to downstream fluid- and solid-mechanics tasks.

These results provide strong evidence that physics representations can transfer beyond a single benchmark family. They also show that cross-domain learning is not a sufficient contribution by itself: the data interface, pre-training objective, treatment of physical structure, and transfer protocol determine what is actually shared. In particular, improving downstream performance after separate fine-tuning is distinct from demonstrating that one jointly trained model can predict strongly heterogeneous outputs without negative transfer.

\subsection{Sparse expert operators and spatial specialization}\label{sec:2.3}

Mixture-of-experts (MoE) models address heterogeneous PDE learning by increasing total representational capacity while activating only a subset of parameters. MoE-POT~\cite{ref8} combines routed and shared experts and reports routing patterns associated with PDE dataset identity. NESTOR~\cite{ref9} introduces a nested design with image-level and local sub-expert routing, demonstrating that global--local hierarchical specialization is already an established direction. SPEAR~\cite{ref15} separates transferable and equation-specific spectral information and aggregates similar experts to limit redundancy. A study of open-channel and porous-media flow~\cite{ref10} also investigates sparse routing as a way to reduce interference between flow regimes.

Spatial specialization also has direct precedents in operator learning. Partition-of-unity MoE-DeepONets~\cite{ref19} combine location-dependent expert contributions, and the more recent HiRefPOU framework~\cite{ref20} uses geometry-aware gating and hierarchical spatial partitions to model localized multiscale behavior. The distinction we investigate is that sparse operator allocation is conditioned jointly on multiscale geometry-aware representations, a global summary of the engineering shape, and the operating conditions --- all within a single model that spans different governing regimes and output types.

PhysOne lies at the intersection of geometry-aware operator learning, cross-domain physics pre-training, and spatially adaptive sparse computation. Its proposed hypothesis is that geometric interaction features may be reused across physical domains more effectively than complete solution operators, provided that physics-dependent transformations retain specialized capacity. We operationalize this idea with continuous geometry encoding, geometric-bias attention, local-and-global conditioned top-$k$ routing, an optional cross-physics memory, and task-specific field decoders. None of these components alone establishes cross-physics generality.

\section{Method}\label{sec:3}

PhysOne maps a geometry--condition pair to a target physical field through four stages: a continuous geometry encoder (Section~\ref{sec:3.2}), a geometry-aware attention operator (Section~\ref{sec:3.3}), a geometry-conditioned sparse mixture of experts (Section~\ref{sec:3.4}), and a cross-physics memory followed by a task-specific decoder (Section~\ref{sec:3.5}). Figure~\ref{fig:1} summarizes the overall pipeline; the following subsections define each stage.

\begin{inlinefigure}
  \begin{minipage}{\linewidth}\centering
    \includegraphics[width=\linewidth]{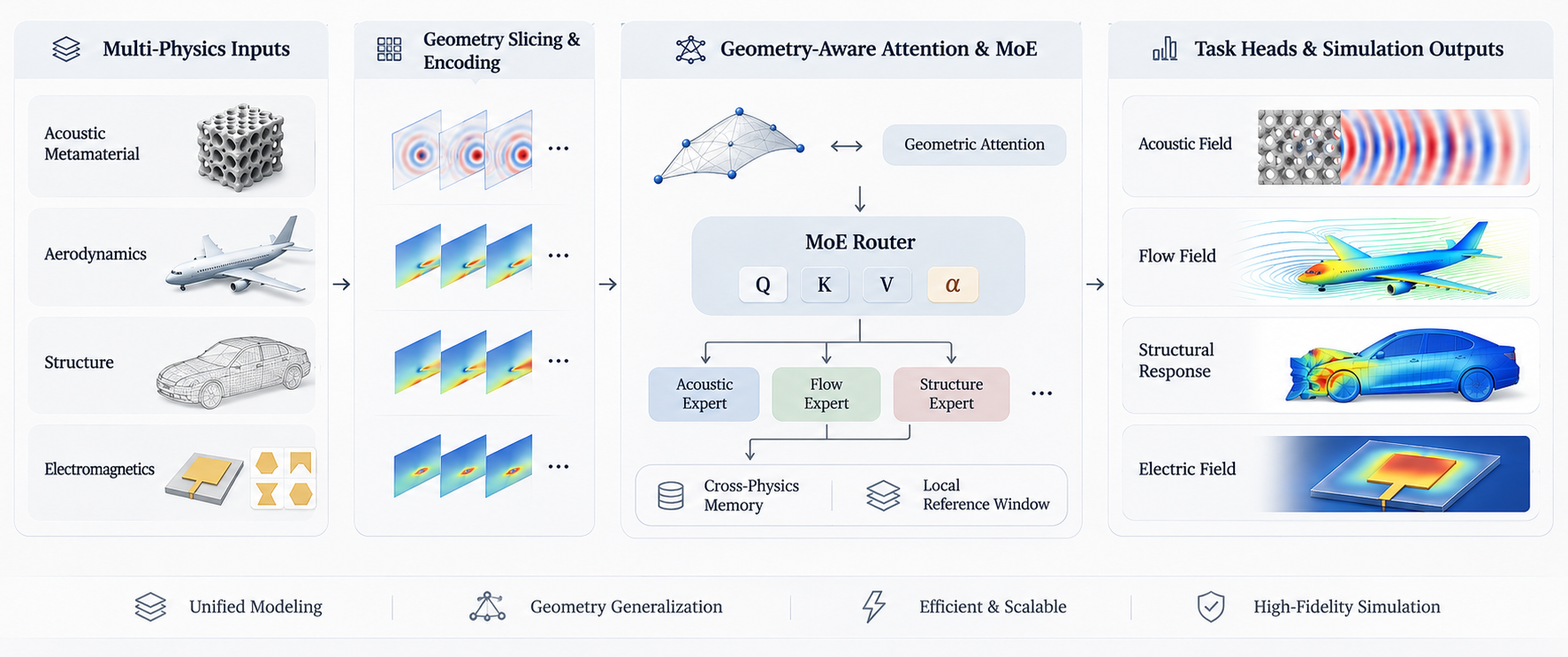}
  \end{minipage}
  \caption{Overview of the PhysOne architecture. Heterogeneous physical inputs --- acoustic metamaterials, aerodynamics, structural and electromagnetic problems --- are first encoded from irregular geometry into continuous latent slices without tokenization. A geometry-aware attention layer operates on the encoded point set with an explicit geometric bias, producing a shared representation for a geometry-conditioned MoE router. The router dispatches to shared and domain-specialized experts (acoustic, flow, structure, and further domains), with a cross-physics memory and a local reference window providing reusable structure and multi-scale context. Task-specific heads reconstruct the corresponding field: acoustic pressure, flow field, structural response, or electric field.}\label{fig:1}
\end{inlinefigure}

\subsection{Problem formulation}\label{sec:3.1}

A physical problem is represented by
\begin{equation}\label{eq:1}
P = \left( \Omega,\, G,\, c,\, a,\, u \right),
\end{equation}
where $\Omega \subset \mathbb{R}^{d}$ is the computational domain, $G = \{(x_i, g_i)\}_{i=1}^{N}$ represents geometry samples and local geometric descriptors, $c$ denotes global operating conditions, $a$ denotes spatially varying input fields or material properties, and $u$ is the target physical field.

The four domains considered in this study correspond to substantially different operators. Aerodynamic simulation maps aircraft geometry and operating variables such as Mach number, angle of attack, and sideslip angle to multiple surface or flow quantities; the AirCraft benchmark varies geometry, speed, angle of attack, and sideslip~\cite{ref7,ref21}. Structural crash prediction maps vehicle geometry and impact conditions to the per-node displacement response of the deforming vehicle; our Car-Crash benchmark uses impact angle as a varying operating parameter. The acoustic problem predicts the complex Helmholtz pressure field
\begin{equation}\label{eq:2}
\nabla \cdot \left( \rho^{-1}(x)\, \nabla p \right) + \frac{\omega^{2}}{K(x)}\, p = s(x),
\end{equation}
or its equivalent homogeneous form under the corresponding source and radiation conditions. The electromagnetic problem is naturally formulated in frequency domain as
\begin{equation}\label{eq:3}
\nabla \times \left( \mu^{-1} \nabla \times \mathbf{E} \right) - \omega^{2} \epsilon \mathbf{E} = i \omega \mathbf{J},
\end{equation}
with geometry-dependent conductor, dielectric, radiation, and excitation boundary conditions.

\subsection{Continuous geometry representation}\label{sec:3.2}

PhysOne does not convert the physical domain into language-like tokens. For every geometric location $i$, we construct a continuous feature
\begin{equation}\label{eq:4}
\mathbf{z}_i^{(0)} = \phi_{\mathrm{in}}\!\left[\, \mathbf{x}_i,\ \mathbf{g}_i,\ \mathbf{a}_i,\ \psi_c(\mathbf{c}) \,\right],
\end{equation}
where $\mathbf{x}_i$ contains coordinates and $\mathbf{g}_i$ may include surface normals, signed-distance information, curvature proxies, boundary labels, local element scale, material identity, or neighborhood statistics. Fields that are unavailable for a given physics domain are masked rather than semantically tokenized.

To reduce sensitivity to mesh density, geometry is described at multiple spatial scales. Instead of creating discrete semantic tokens, we construct a hierarchy of continuous geometric reference sets
\begin{equation}\label{eq:5}
\mathcal{R}^{(l)} = \{\, r_m^{(l)} \,\}_{m=1}^{M_l},
\end{equation}
obtained through deterministic sampling, farthest-point sampling, mesh coarsening, or learned continuous anchor placement. Each original point remains a query position, and reference locations are used only to reduce the cost of long-range interaction. This distinction is important: the model never predicts or processes a vocabulary of geometry tokens.

\subsection{Geometry-aware attention}\label{sec:3.3}

Conventional attention evaluates feature similarity through $QK^{\top}$. For physical simulation, this is insufficient because two points with similar latent features may play completely different roles if they occupy different locations relative to walls, interfaces, edges, impact regions, or wavelength-scale structures. We therefore augment attention with a geometric interaction kernel.

For attention head $h$,
\begin{equation}\label{eq:6}
q_i^{h} = W_Q^{h} z_i, \qquad k_j^{h} = W_K^{h} z_j, \qquad v_j^{h} = W_V^{h} z_j .
\end{equation}

A relative geometric descriptor is defined as
\begin{equation}\label{eq:7}
r_{ij} = \left[\, x_i - x_j,\ \|x_i - x_j\|,\ n_i^{\top} n_j,\ d_i,\ d_j,\ s_{ij} \,\right],
\end{equation}
where the specific components are enabled only when available, and $d_i$ and $d_j$ denote local geometric scalars such as signed distance or boundary proximity while $s_{ij}$ denotes a neighborhood-topology indicator. The scalar geometric bias is
\begin{equation}\label{eq:8}
b_{ij}^{h} = \phi_g^{h}(r_{ij}),
\end{equation}
and the attention coefficient becomes
\begin{equation}\label{eq:9}
A_{ij}^{h} = \mathrm{softmax}_j\!\left[\, \frac{(q_i^{h})^{\top} k_j^{h}}{\sqrt{d_h}} + \beta_h\, b_{ij}^{h} \,\right].
\end{equation}

The updated representation is
\begin{equation}\label{eq:10}
\tilde{z}_i = \mathrm{Concat}_h\!\left( \sum_{j \in N(i)} A_{ij}^{h}\, v_j^{h} \right).
\end{equation}

This formulation separates content similarity from geometric compatibility. PhysOne generalizes the idea to heterogeneous physical domains and integrates it with expert routing.

The neighborhood $N(i)$ may combine local neighbors and a small number of multiscale reference anchors. Local interactions capture short-range differential structure, while anchor interactions approximate long-range coupling. This is particularly relevant for aerodynamic pressure communication across an aircraft body, structural load transmission, acoustic interference, and electromagnetic radiation.

\subsection{Geometry-conditioned mixture of experts}\label{sec:3.4}

A purely shared operator forces the same parameters to simultaneously model nonlinear structural impact, elliptic or wave-like acoustic propagation, fluid dynamics, and Maxwell fields. We instead introduce a sparse MoE block containing one shared expert $E_s$ and $E$ routed experts
\begin{equation}\label{eq:11}
\{E_1, \dots, E_E\}.
\end{equation}

The global geometry representation is
\begin{equation}\label{eq:12}
\hat{z} = \mathrm{Pool}\!\left( \{\tilde{z}_i\}_{i=1}^{N} \right),
\end{equation}
where the pooling operation is permutation invariant. The routing logits are
\begin{equation}\label{eq:13}
l_i = W_r\!\left[\, \tilde{z}_i;\ \hat{z};\ \psi_c(c) \,\right],
\end{equation}
the routing probabilities before top-$k$ selection are
\begin{equation}\label{eq:14}
\pi_i = \mathrm{softmax}(l_i),
\end{equation}
and only the top-$k$ experts are activated:
\begin{equation}\label{eq:15}
h_i = E_s(\tilde{z}_i) + \sum_{e \in \mathrm{TopK}(\pi_i)} \pi_{ie}\, E_e(\tilde{z}_i).
\end{equation}

The shared expert is intended to capture reusable interactions associated with geometric continuity, boundary localization, and smooth field transport, while the routed experts provide capacity for specialization across physical regimes.

The proposed router differs from a fixed task classifier. It is conditioned on geometry and operating conditions, so two samples from the same nominal physical domain may activate different expert mixtures. This property is important for future coupled problems, where a single sample may contain regions governed by qualitatively different regimes.

To prevent collapse onto a small number of experts, training includes the standard utilization regularizer
\begin{equation}\label{eq:16}
\mathcal{L}_{\mathrm{balance}} = E \sum_{e=1}^{E} f_e\, p_e,
\end{equation}
where $f_e$ is the fraction of locations assigned to expert $e$ and $p_e$ is its average router probability.

\subsection{Cross-physics memory and task-specific decoders}\label{sec:3.5}

The cross-physics memory is a learnable set
\begin{equation}\label{eq:17}
M = \{ m_1, \dots, m_R \},
\end{equation}
which stores reusable latent motifs rather than raw samples. Each field location queries this memory through
\begin{equation}\label{eq:18}
c_i^{M} = \mathrm{Attn}(h_i, M, M),
\end{equation}
and the updated representation is
\begin{equation}\label{eq:19}
\hat{h}_i = h_i + \gamma\, c_i^{M}.
\end{equation}

The memory is intended to capture shared structures such as boundary layers, propagating fronts, localized concentration, periodic responses, discontinuity neighborhoods, and long-range interaction patterns. Each task-specific decoder receives the resulting memory-augmented representation.

Because target fields differ in dimension and semantics, PhysOne does not force a universal output dimension. For task $t$, the decoder produces
\begin{equation}\label{eq:20}
\hat{u}^{(t)} = D_t\!\left( \{\hat{h}_i\} \right).
\end{equation}

The electromagnetic decoder predicts the selected electric-field representation.

\subsection{Training objective}\label{sec:3.6}

The primary training error is normalized relative $L_2$,
\begin{equation}\label{eq:21}
\mathcal{L}_{\mathrm{rel}} = \frac{\|\hat{\mathbf{u}} - \mathbf{u}\|_2}{\|\mathbf{u}\|_2 + \epsilon}.
\end{equation}

The total objective is
\begin{equation}\label{eq:22}
\mathcal{L} = \mathcal{L}_{\mathrm{rel}} + \lambda_b \mathcal{L}_{\mathrm{boundary}} + \lambda_{\mathrm{bal}} \mathcal{L}_{\mathrm{balance}} + \lambda_M \mathcal{L}_{\mathrm{memory}} .
\end{equation}

Boundary consistency is included only when boundary metadata are available; the method therefore does not depend on having an analytical PDE residual for every industrial dataset.

\section{Experimental Setup}\label{sec:4}

The experimental program covers four engineering regimes chosen to maximize heterogeneity in geometry, governing equations, field representation, and parameterization.

\subsection{Domains}\label{sec:4.1}

\begin{table}[htbp]
\centering
\caption{Engineering benchmarks, operating conditions, and prediction targets.}\label{tab:1}
\small\setlength{\tabcolsep}{4pt}
\renewcommand{\arraystretch}{1.2}
\begin{tabularx}{\linewidth}{@{}>{\raggedright\arraybackslash}p{.153\linewidth} *{4}{>{\raggedright\arraybackslash}X}@{}}
\toprule
\textbf{Domain} & \textbf{Geometry} & \textbf{Main conditions} & \textbf{Output in current pipeline} & \textbf{Physical character} \\
\midrule
\textbf{AirCraft} & 3-D aircraft surface / mesh & Mach, AoA, sideslip & Six aerodynamic fields & Fluid dynamics \\
\textbf{Car-Crash} & 3-D vehicle finite-element geometry & Impact angle & Per-node displacement trajectory & Nonlinear structural dynamics \\
\textbf{Helmholtz} & 2-D crystalline acoustic metamaterial & Frequency, wavenumber, geometric parameters & $[\mathrm{Re}(p), \mathrm{Im}(p)]$ & Frequency-domain acoustics \\
\textbf{Electro\-magnetics} & 3-D Automotive body with variable roof aperture & Sunroof length and width ratios; 1.2 GHz excitation & 9 cabin field components (near field); $E_\phi$ radiation pattern (far field) & Frequency-domain Maxwell \\
\bottomrule
\end{tabularx}
\end{table}

\subsection{Per-task details}\label{sec:4.2}

\textbf{(a) AirCraft.} The local experiments use six output channels and three operating-condition variables.

\textbf{(b) Car-Crash.} Our Car-Crash benchmark comprises full-vehicle meshes simulated over a range of impact angles. The target is the displacement trajectory of each mesh node. The two vehicles shown here alone comprise 979,455 and 2,255,294 nodes respectively, before the deterministic subsampling used in some evaluations. Section~\ref{sec:5.1} reports the best full-mesh result. Section~\ref{sec:5.2.2} shows two vehicles from the same benchmark at a common impact angle.

\textbf{(c) Helmholtz.} The dataset represents complex pressure through real and imaginary channels. The Helmholtz configuration uses nine condition variables:
\begin{equation}\label{eq:23}
[\, f,\ k,\ c,\ \rho,\ r,\ r_{\mathrm{inner}},\ g,\ h,\ n_c \,],
\end{equation}
corresponding to frequency, wavenumber, acoustic speed, density, characteristic geometric parameters, grid scale, and crystal count. The Helmholtz task comprises 17,578 training and 4,400 test samples.

\textbf{(d) Electromagnetics.} The benchmark concerns a car body with a variable roof aperture (sunroof), simulated by full-wave analysis. The sunroof is parameterized by two ratios --- its length $L$ and width $W$ relative to the maximum footprint of the aperture region --- and a 100-point two-dimensional Latin-hypercube design covers $L, W \in [0.60, 0.98]$. All designs share a single excitation (1.2 GHz, unit-amplitude current source), so the dataset is a pure geometry sweep in which the only geometric variation is the sunroof aperture, its radiating transition mesh, and the curved glass surface.

For all four domains, relative $L_2$ is defined as
\begin{equation}\label{eq:24}
\epsilon_{\mathrm{rel}} = \frac{\|\hat{\mathbf{u}} - \mathbf{u}\|_2}{\|\mathbf{u}\|_2}.
\end{equation}

We trained and evaluated four model configurations on the same data splits within each domain. These comprised independently trained single-domain operators, a dense shared multitask model, a geometry-aware shared model without expert routing, and the complete PhysOne model. The geometry-aware shared model provides the control for sparse routing. Section~\ref{sec:5.1} reports the task-level errors of PhysOne, and Section~\ref{sec:5.2} examines individual field reconstructions, including acoustic pressure at several frequencies and both near- and far-field electromagnetic predictions.

\section{Results and Discussion}\label{sec:5}

\subsection{Task-level results}\label{sec:5.1}

Table~\ref{tab:2} gives the best task-level relative $L_2$ errors of PhysOne. Electromagnetic near- and far-field predictions have separate entries because their targets and evaluation grids differ. Section~\ref{sec:5.2} gives errors for the individual cases displayed in the figures.

\begin{table}[htbp]
\centering
\caption{Best task-level relative $L_2$ errors of PhysOne.}\label{tab:2}
\small\setlength{\tabcolsep}{4pt}
\renewcommand{\arraystretch}{1.2}
\begin{tabularx}{\linewidth}{@{}>{\raggedright\arraybackslash}p{.31\linewidth} >{\centering\arraybackslash}p{.24\linewidth} >{\raggedright\arraybackslash}X@{}}
\toprule
\textbf{Task} & \textbf{Best relative $L_2$ error} & \textbf{Prediction target} \\
\midrule
AirCraft & \textbf{0.0645} & six-channel aerodynamic field \\
Car-Crash & \textbf{0.0042} & full-mesh per-node displacement prediction \\
Helmholtz & \textbf{0.0160} & complex acoustic pressure prediction \\
Electromagnetics, near field & \textbf{0.0157} & nine cabin field components \\
Electromagnetics, far field & \textbf{0.0047} & antenna radiation pattern \\
\bottomrule
\end{tabularx}
\end{table}

\subsection{Qualitative field reconstruction}\label{sec:5.2}

Figures~\ref{fig:2}--\ref{fig:6} show PhysOne predictions for several held-out samples. For AirCraft, Helmholtz, and the electromagnetic near and far fields, rows (a)--(c) show three cases in each figure. For Car-Crash, Figure~\ref{fig:3} shows two vehicles from three viewpoints at the frame of maximum mean nodal displacement magnitude.

\subsubsection{AirCraft}\label{sec:5.2.1}

Figure~\ref{fig:2} shows two components of the six-channel aerodynamic surface field for three inflow cases, rendered on the original 331,971-point surface mesh. The six-component field is computed at 6,526 voxel centres and mapped to the surface by inverse-distance weighting ($k=4$, $w = 1/d^2$); the reported metric (relative $L_2 = 0.0370$--0.0391) is evaluated at the voxel centres, not on the displayed surface. We use channel indices to identify the two fields in our local data. Component 2 carries the largest per-point variance and appears as a smooth, broadly distributed field over the suction surface, whereas component 4 is zero-mean with strong spanwise striations.

Two of the three cases share a geometry and differ only in the inflow angle, while the third keeps the inflow conditions and changes the airframe; the set therefore separates the effect of the operating point from that of the geometry. The figure shows both effects. The inflow-angle change thickens the spanwise striation bands of component 4 and shifts the high-magnitude area of component 2 toward the outboard section, and the prediction follows both changes. Across the three cases, the largest residuals occur along the striations in component 4 and near the wing root.

\begin{inlinefigure}
  \begin{minipage}{.94\linewidth}\centering
    {\small\bfseries\fieldcolumns}
    \includegraphics[width=\linewidth]{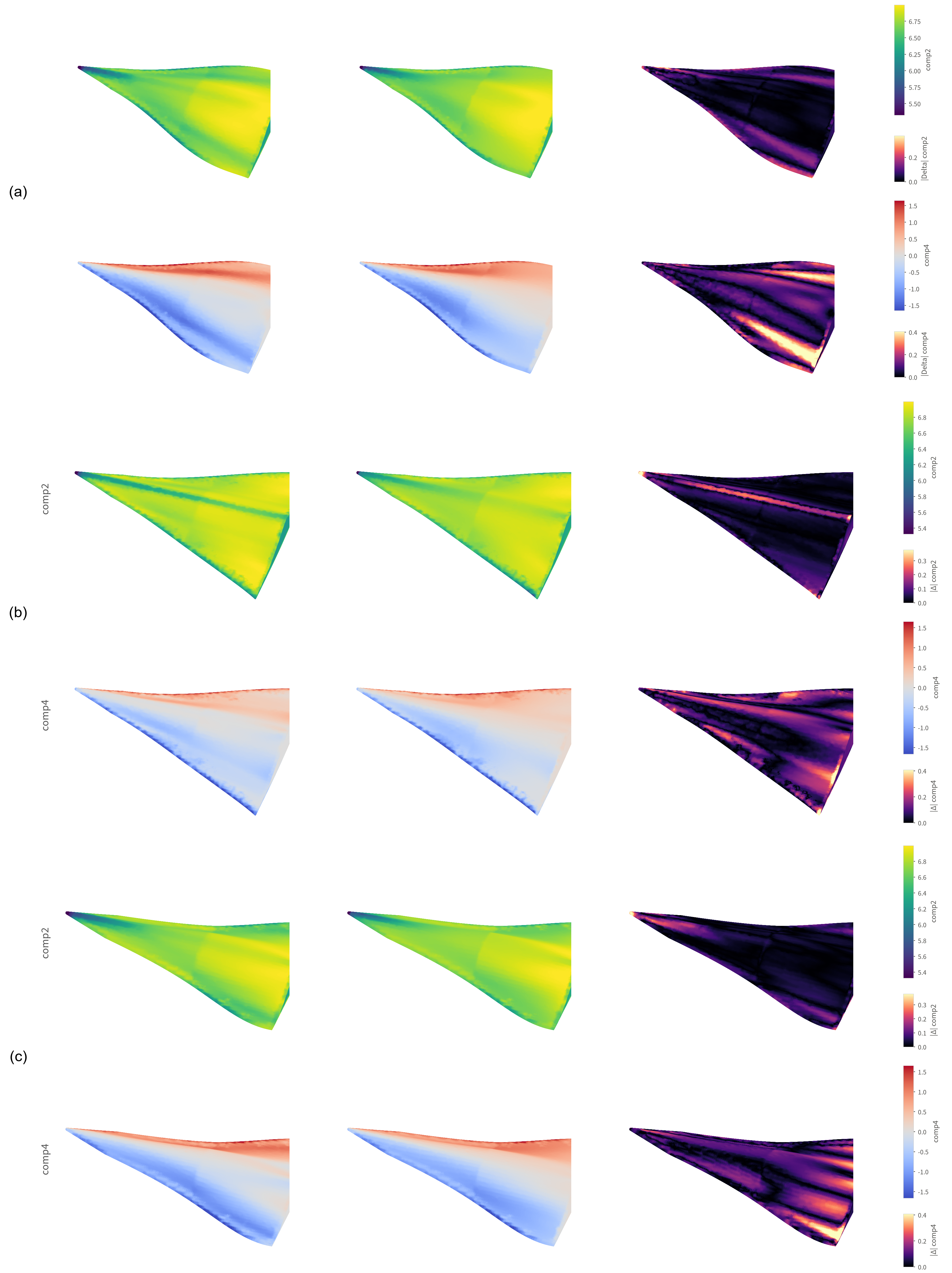}
  \end{minipage}
  \caption{AirCraft aerodynamic surface field for three cases, rows (a)--(c); two components per case. Columns: ground truth, prediction, absolute error. Colour scales as labelled.}\label{fig:2}
\end{inlinefigure}

\clearpage
\subsubsection{Car-Crash}\label{sec:5.2.2}

Figure~\ref{fig:3} shows the per-node displacement magnitude $|u| = \|\mathbf{x}(t) - \mathbf{x}(t_0)\|$ on the complete vehicle mesh at frame 14, where the displacement magnitude averaged over all mesh nodes reaches its maximum. Rows (a)--(c) are three viewpoints; the two column pairs are two vehicles simulated under the same interpolated impact condition ($+3.4^\circ$), the Chevy Silverado (979,455 nodes, 41 rollout steps) and the Toyota (2,255,294 nodes, 25 rollout steps). Within each pair the left panel is ground truth and the right is the PhysOne prediction, rendered with an identical camera and an identical per-vehicle colour scale, so the two panels of a pair can be read against each other directly. The two vehicles do not share a colour scale: the windows are the 2nd--99th percentile of each vehicle's own trajectory, 60--540 mm and 60--580 mm respectively.

\begin{inlinefigure}
  \begin{minipage}{\linewidth}\centering
    \includegraphics[width=\linewidth]{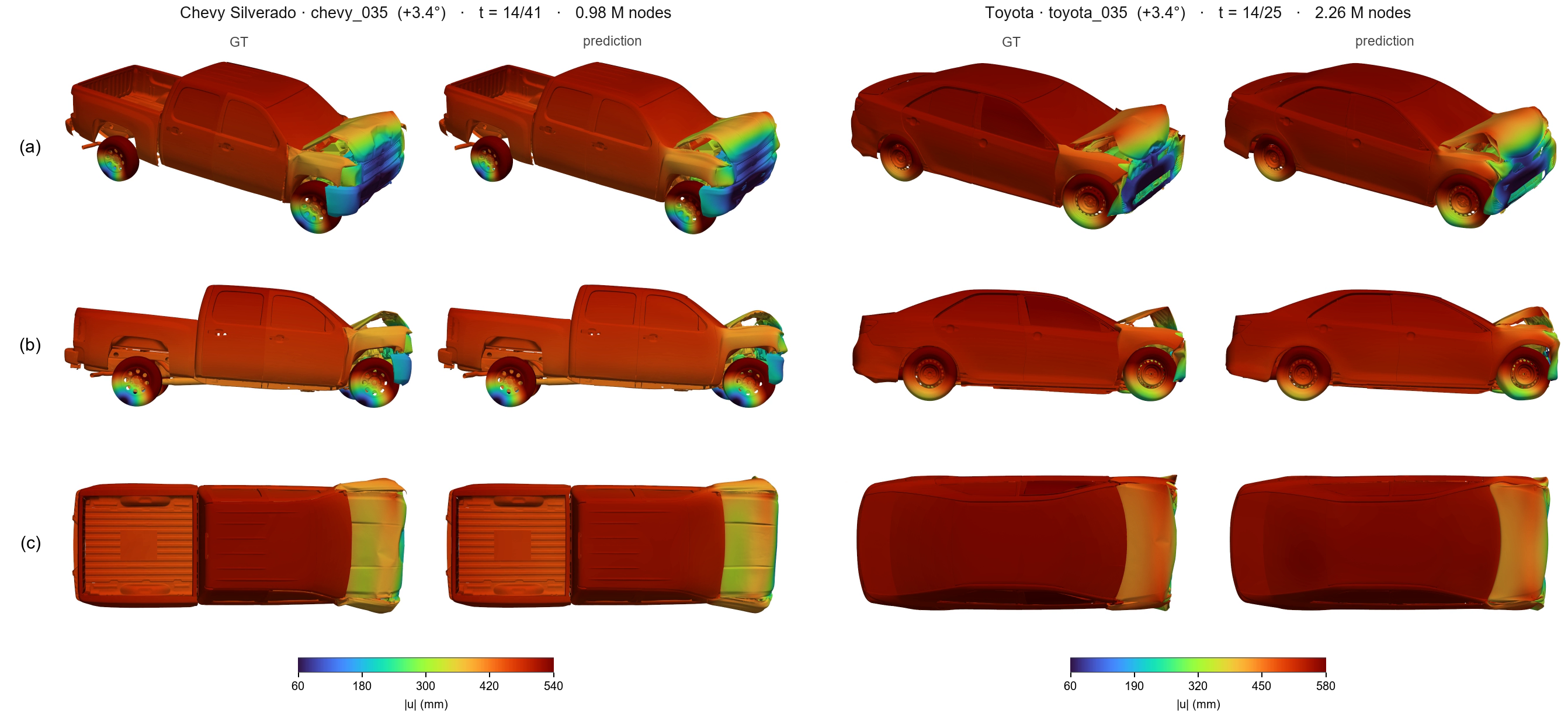}
  \end{minipage}
  \caption{Car-Crash displacement magnitude on the complete vehicle meshes at frame 14, the frame of maximum mean nodal displacement magnitude. Rows (a)--(c): front three-quarter, side and top views. Columns: Chevy Silverado (left pair) and Toyota (right pair), ground truth on the left and prediction on the right within each pair.}\label{fig:3}
\end{inlinefigure}

At this instant the field is dominated by a near-uniform translation of the body --- most of the passenger cell, the bed and the roof sit in the top colour band --- on which the front-end impact zone is superimposed as a compact low-displacement region. The prediction reproduces the body level, the extent and boundary of the front-end patch, and the wheel pattern in both vehicles. The visible residual concentrates in the same region: at the boundary of the front-end patch and around the wheel arches, where the ground-truth patch is somewhat more compactly separated from its surroundings than the prediction's, while the passenger cell, roof and bed --- the parts that move the most --- are reproduced with no visible difference at this rendering scale.

For the Chevrolet Silverado and Toyota shown in Figure~\ref{fig:3}, the trajectory-mean relative $L_2$ errors of the corresponding PhysOne predictions are 1.02\% over 41 steps and 0.52\% over 25 steps, respectively. The final-step errors are 1.83\% and 0.69\% in the same order.

\clearpage
\subsubsection{Helmholtz}\label{sec:5.2.3}

Figure~\ref{fig:4} shows the complex pressure magnitude $|p|$ in a two-dimensional crystalline acoustic metamaterial (split-ring resonator chain) at three frequencies spanning about one octave. Within each row the upper panel shows the full computational domain, with the panel aspect ratio set strictly equal to the true data span, and the lower panel zooms on the first three scatterer periods. The prediction reproduces the standing-wave pattern inside the first ring, the channel interference between rings, and the amplitude decay along the chain.

\begin{inlinefigure}
  \begin{minipage}{\linewidth}\centering
    {\small\bfseries\fieldcolumns}
    \includegraphics[width=\linewidth]{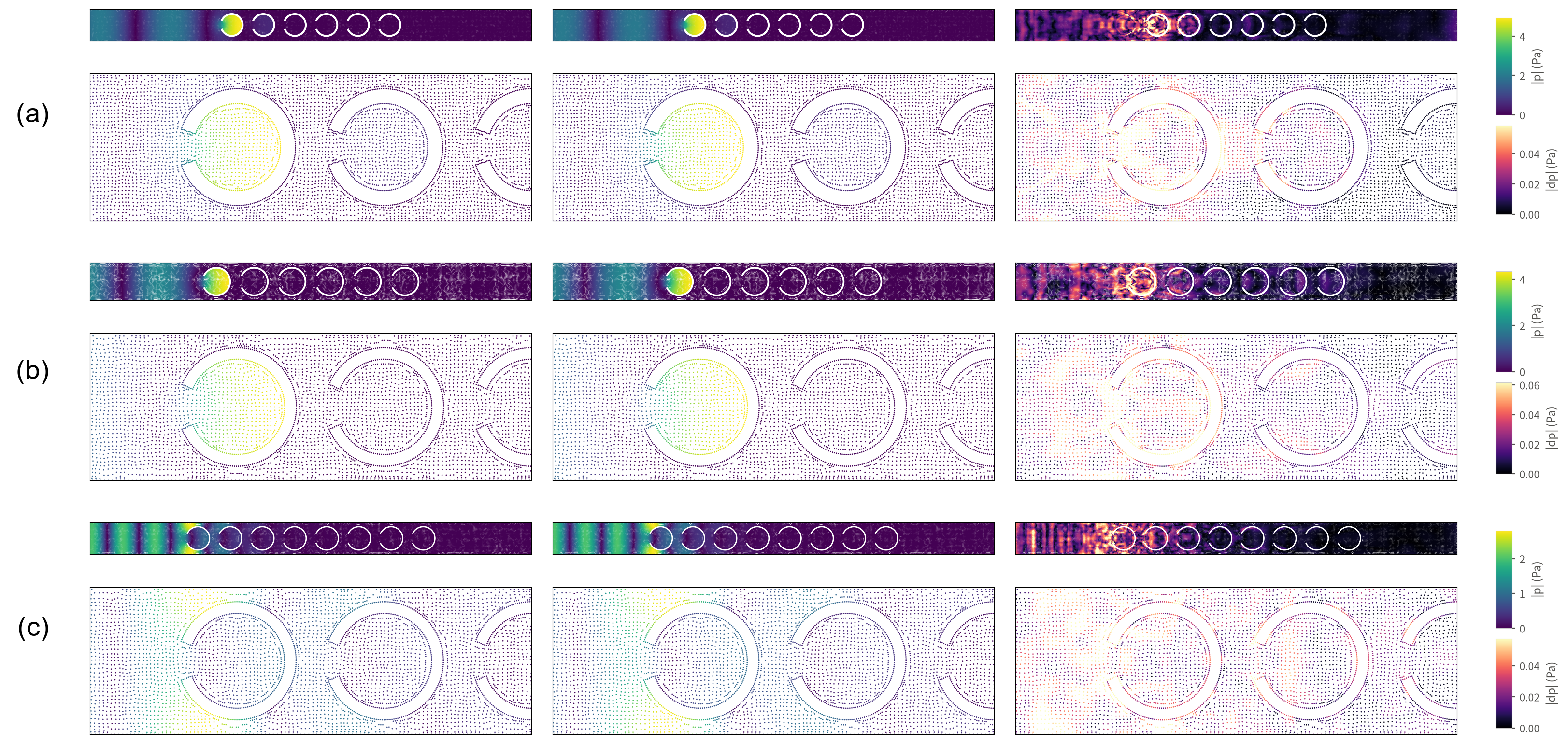}
  \end{minipage}
  \caption{Phononic-crystal acoustic field for three cases, rows (a)--(c): $|p|$ ground truth, prediction, $|\Delta p|$. Upper panel of each row: full domain at the true data aspect ratio; lower panel: zoom on the first three scatterer periods. Colour scales as labelled; white gaps are regions without data points (split-ring voids).}\label{fig:4}
\end{inlinefigure}

The three cases probe materially different regimes. At the lowest frequency the field is dominated by a single strong resonance concentrated in the first ring; at the intermediate frequency the energy is distributed over the first two or three rings; and at the highest frequency the pattern becomes dominated by short-wavelength interference between neighbouring rings with a much lower overall amplitude. Pointwise error follows the same trend as the relative $L_2$ (0.016--0.024, smallest for the resonant low-frequency case and largest where the field is dominated by fine inter-ring structure). The error increases with frequency across these three selected examples. This observation motivates frequency-resolved evaluation but does not establish a monotonic trend across the full test set.

\clearpage
\subsubsection{Electromagnetics, near field}\label{sec:5.2.4}

Figure~\ref{fig:5} shows the total electric field $E_{\mathrm{total}}$ in the vehicle cabin for three held-out designs, rendered as an X-ray point cloud in which opacity is proportional to field strength, together with a semi-transparent glass roof shell extracted from the topmost occupied voxel in each column. The point set itself traces the full vehicle silhouette --- hood, window glass, roof, and wheel-arch cutouts --- so no external mesh is required. The antenna hotspot at the roof glass reaches approximately 51 V, and the prediction reproduces both the hotspot and the standing-wave structure in the cabin. The residual is confined to the aperture edge and the weak-field interior; for the design in row (a) the 99th-percentile absolute error is 0.0087 V, reported in the archive as approximately 0.24\% of the peak field.

\begin{inlinefigure}
  \begin{minipage}{\linewidth}\centering
    {\small\bfseries\fieldcolumns}
    \includegraphics[width=\linewidth]{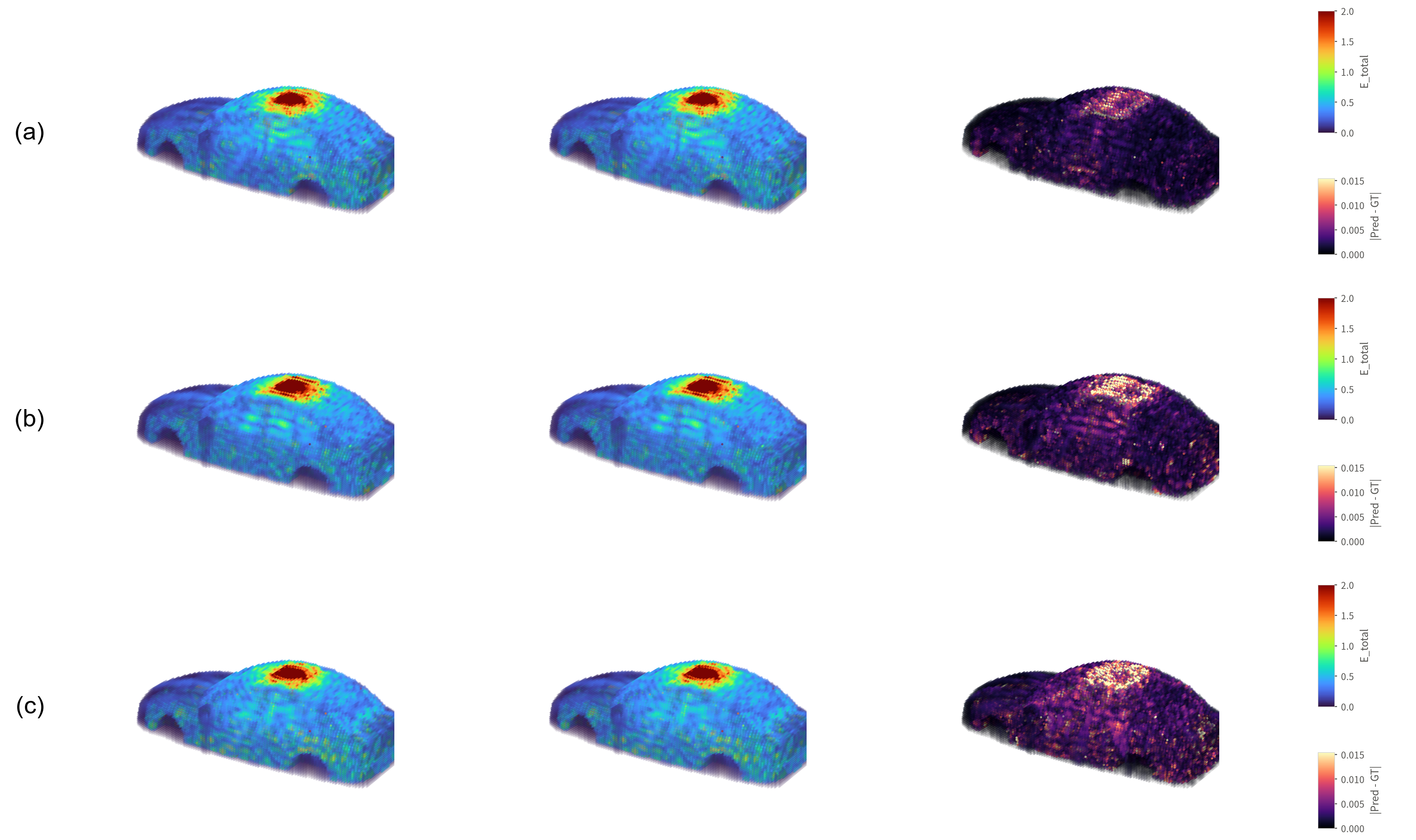}
  \end{minipage}
  \caption{Electromagnetic near field for three held-out designs, rows (a)--(c): $E_{\mathrm{total}}$ rendered as an X-ray vehicle point cloud. From left to right: ground truth, prediction, and absolute error.}\label{fig:5}
\end{inlinefigure}

The three designs differ markedly in aperture geometry, from a tall narrow opening to a small one. The hotspot position tracks the aperture while the cabin standing-wave pattern reorganizes substantially, and the prediction follows both. The macro relative $L_2$ rises only from 0.0127 to 0.0169, indicating comparable errors across the three selected aperture geometries.

\clearpage
\subsubsection{Electromagnetics, far field}\label{sec:5.2.5}

Figure~\ref{fig:6} shows the antenna far-field radiation pattern with the plotted radial coordinate set to $r = E_\phi$ (reported in volts) on a spherical grid of 65,341 directions, for three held-out designs. Both the lobed structure and the fine diffraction striations near the nadir are reproduced; the error shell shows that the residual lives on the deep nulls and low-order lobe intersections, where the absolute field is small and therefore contributes little to the pooled relative error.

\begin{inlinefigure}
  \begin{minipage}{\linewidth}\centering
    {\small\bfseries\fieldcolumns}
    \includegraphics[width=\linewidth]{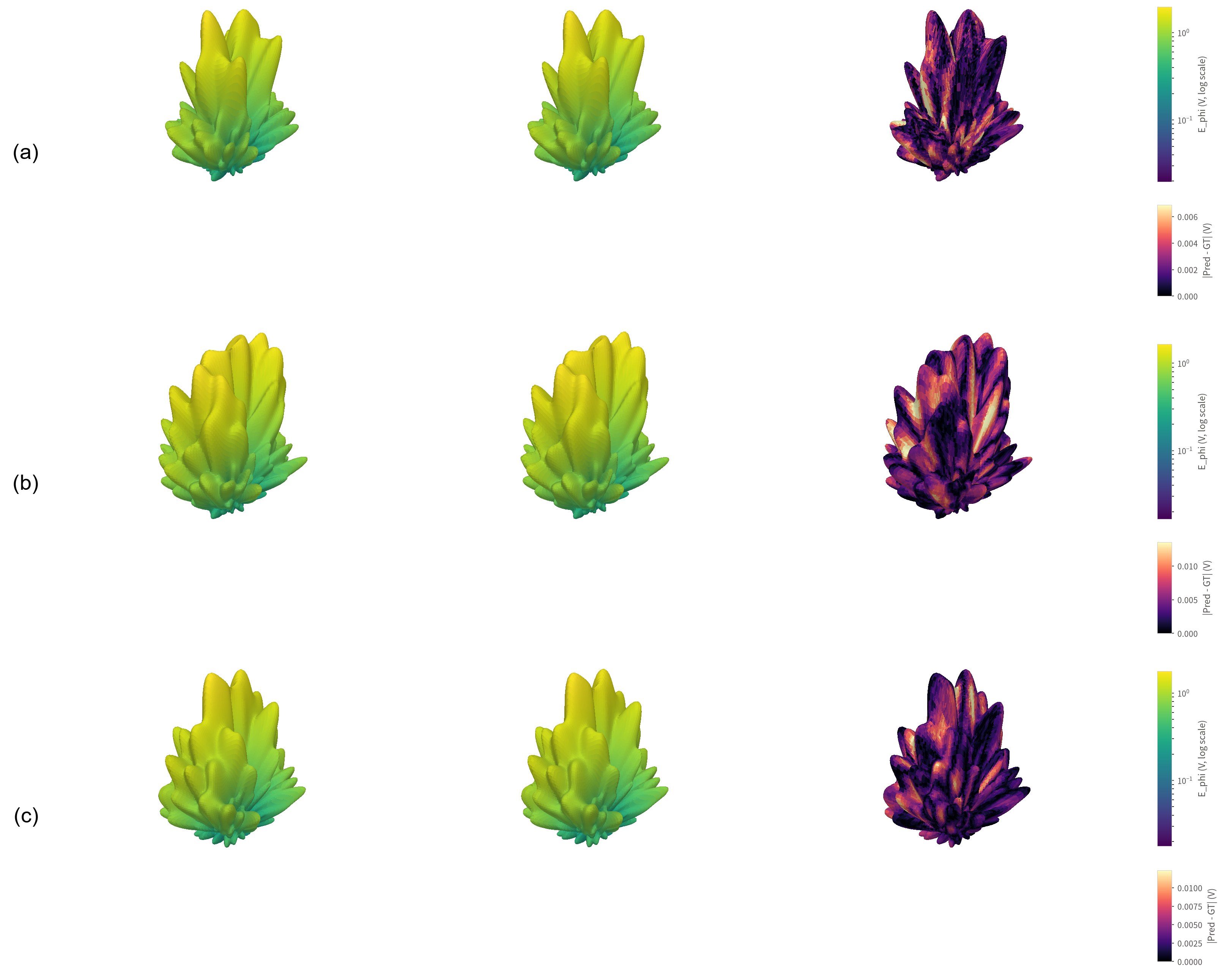}
  \end{minipage}
  \caption{Electromagnetic far field for three held-out designs, rows (a)--(c): $E_\phi$ rendered as a three-dimensional radiation pattern with radial coordinate $r = E_\phi$ (reported in volts). From left to right: ground truth, eight-seed ensemble prediction, and absolute error.}\label{fig:6}
\end{inlinefigure}

The three patterns differ mainly in the relative weight of the upper and lower lobe clusters and in the depth of the nulls between them, which is exactly the part of the field most sensitive to aperture size. The pooled relative $L_2$ remains in the range 0.0043--0.0080 ($R^2 \ge 0.99988$), and in all three cases the error is confined to the null regions rather than to the lobe maxima --- the behaviour that the bounded absolute-error rendering is designed to expose.

\section{Conclusion}\label{sec:6}

This work introduces PhysOne 1.0, a physics foundation model based on geometry-aware attention and a mixture of experts. The central design premise is that heterogeneous physical systems should share representations where transfer is scientifically plausible --- especially geometry, boundary structure, locality, and multiscale spatial interaction --- while retaining specialized operator capacity where governing physics diverges.

PhysOne 1.0 therefore avoids conventional tokenization and operates directly on continuous geometric and physical samples. Geometric attention modifies feature interaction using spatial displacement, orientation, neighborhood, and boundary information. Sparse geometry-conditioned experts separate acoustic, fluid, structural, and electromagnetic specialization while retaining shared expert capacity and a reusable cross-physics memory. Task-specific decoders reconstruct heterogeneous field representations without requiring a universal output tensor.

The experiments covered four engineering domains with different governing equations, discretizations, and output fields. The best task-level relative $L_2$ errors of PhysOne 1.0 were 0.0645 for AirCraft, 0.0042 for Car-Crash, 0.0160 for Helmholtz, 0.0157 for the electromagnetic near field, and 0.0047 for the far field. These results establish task-level reference points for unified surrogate modelling across engineering physics.

{\small

}
\end{document}